\documentclass[conference]{IEEEtran}
\IEEEoverridecommandlockouts

\usepackage{cite}
\usepackage{amsmath,amssymb,amsfonts}
\usepackage{algorithmic}
\usepackage{graphicx}
\usepackage{textcomp}
\usepackage{xcolor}
\usepackage{hyperref}
\def\BibTeX{{\rm B\kern-.05em{\sc i\kern-.025em b}\kern-.08em
    T\kern-.1667em\lower.7ex\hbox{E}\kern-.125emX}}
\begin{document}

\title{Demo: Intent-Driven Conversational Root Cause Analysis in Kubernetes Using LLMs and Dependency Graphs\\
{}
}


\author{
\IEEEauthorblockN{Pedro R. Tomas}
\IEEEauthorblockA{\textit{OneSource}\\
pedro.tomas@onesource.pt}
\IEEEauthorblockA{\textit{University of Coimbra, CISUC, DEI}\\
Coimbra, Portugal\\
tomas@dei.uc.pt}
\and
\IEEEauthorblockN{Tomas Dias}
\IEEEauthorblockA{\textit{OneSource}\\
Coimbra, Portugal\\
tomas.dias@onesource.pt}
\and
\IEEEauthorblockN{Marco Neto}
\IEEEauthorblockA{\textit{OneSource}\\
Coimbra, Portugal\\
marco.neto@onesource.pt}
\and
\IEEEauthorblockN{Luis Rosa}
\IEEEauthorblockA{\textit{OneSource} \\
Coimbra, Portugal \\
luis.rosa@onesource.pt}
\and 
\IEEEauthorblockN{Jorge Proença}
\IEEEauthorblockA{\textit{OneSource}\\
Coimbra, Portugal\\
jorge.proenca@onesource.pt}
\and
\IEEEauthorblockN{Tiago Cruz}
\IEEEauthorblockA{\textit{University of Coimbra, CISUC, DEI} \\
Coimbra, Portugal \\
tjcruz@dei.uc.pt}
\and
\IEEEauthorblockN{Luis Cordeiro}
\IEEEauthorblockA{\textit{OneSource}\\
Coimbra, Portugal\\
cordeiro@onesource.pt}
}

\maketitle

\begingroup
\renewcommand{\thefootnote}{}
\footnotetext{%
  \raggedright
  \textcopyright{} 2026 IEEE. Personal use of this material is permitted.
  Permission from IEEE must be obtained for all other uses, in any current
  or future media, including reprinting/republishing this material for
  advertising or promotional purposes, creating new collective works,
  for resale or redistribution to servers or lists, or reuse of any
  copyrighted component of this work in other works.
  \par
}
\endgroup
\begin{abstract}

Root Cause Analysis in cloud-native environments remains challenging due to the dynamic nature of micro-services and the operational expertise required for diagnosis. While recent approaches advance multimodal Root Cause Analysis through learning-based techniques, limited attention has been given to interactive workflows and real-time operational integration. This demo presents an end-to-end RCA framework combining multimodal analysis with an intent-driven conversational interface for Kubernetes environments. The system integrates real-time log ingestion, root cause ranking based on graph correlations and anomaly signals, and LLM-assisted reasoning to support human-in-the-loop diagnosis and operational control. Through a unified dashboard, users can inspect logs, visualise environment topology, and perform pod-level RCA without requiring Kubernetes expertise or command-line knowledge. The demonstration showcases the framework on a containerised testbed featuring OWASP Juice Shop and PostgreSQL, highlighting practical Root Cause Analysis workflows enabled by conversational interaction and graph-based exploration.

\end{abstract}


\section{Introduction}

Cloud-native applications composed of loosely coupled micro-services introduce significant complexity for fault diagnosis, as failures propagate across services and infrastructure layers under dynamic deployment conditions. Root Cause Analysis (RCA) has therefore become a critical capability for maintaining reliability in Kubernetes-based environments. Existing approaches primarily leverage logs, distributed traces, or performance metrics, with recent multimodal systems improving localisation accuracy through graph-based and learning-driven techniques. However, most solutions focus on algorithmic advances and offline evaluation, offering limited support for real-time operational workflows and interactive diagnosis.

In this demo, and to the best of authors knowledge, we present a novel end-to-end RCA framework designed for cloud-native environments that bridges automated analysis with human-in-the-loop interaction. The system comprises a Core multimodal analysis engine and an interactive Dashboard. The Core orchestrates observability ingestion, dependency graph construction, intent detection, and root cause ranking, while integrating Large Language Models (LLMs) with contextual reasoning and actionable insights. The Dashboard provides real-time visualization of logs, errors, and environment topology, together with an intent-driven conversational interface that enables users to perform RCA and operational actions using natural language.

The proposed framework emphasises practical usability by abstracting Kubernetes complexity and supporting intention-driven analysis without requiring command-line expertise. The live demonstration showcases the system on a Kubernetes testbed, deploying OWASP Juice Shop and PostgreSQL, illustrating interactive RCA workflows across application and infrastructure layers.

\section{Related Work}

RCA in micro-services-based systems has been extensively studied using logs, traces, and performance metrics, with prior surveys organizing approaches by observability modality and learning paradigm \cite{b1}. Recent systems leverage graph representations and learning-driven techniques for automated fault localisation, including performance debugging based on Variational Autoencoder (VAE)  (Sage \cite{b5}), unsupervised GNN analysis of distributed traces (Sleuth \cite{b3}), reinforcement-learning-based dependency graph pruning (TraceDiag \cite{b4}), graph autoencoders for zero-label failure localisation (DeepHunt \cite{b6}), and multimodal failure prediction coupled with RCA (InstantOps \cite{b2}). While these methods achieve strong localisation accuracy, they remain largely algorithm-centric, typically producing ranked service candidates through offline or semi-online pipelines, with limited explainability, conversational interaction, or integration into operational workflows.

Complementary recent efforts investigate LLM-assisted RCA under low-label regimes \cite{b7}. More recently, LLMs have been incorporated into cloud incident management pipelines to automate diagnostic summarisation and root cause categorisation, as in RCACopilot \cite{b9}, or extended into tool-augmented agents capable of dynamically querying logs and diagnostic such as RCAgent \cite{b11}. Although these demonstrate the feasibility of autonomous information gathering and reasoning, they primarily operate over unstructured textual artifacts, rely on predefined handlers or retrieval-heavy workflows, and lack explicit modelling of micro-service dependency graphs and multimodal observability, limiting their ability to perform structural exploration and real-time system reasoning.


\section{System Overview}

\begin{figure}[htbp]
\centerline{\includegraphics[width=0.95\linewidth]{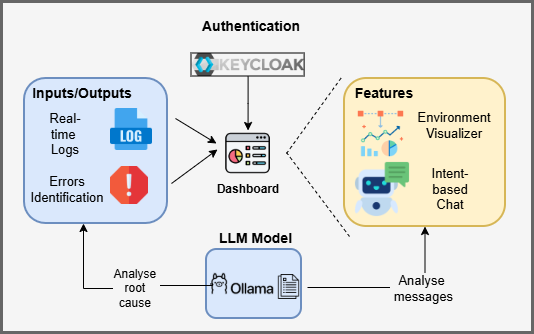}}
\caption{System High-Level Overview}
\label{fig:system_overview}
\end{figure}

Figure \ref{fig:system_overview} illustrates the system architecture and its primary functional components, highlighting the interaction between data ingestion, analysis engines, and user-facing capabilities. Real-time logs and detected errors are ingested and forwarded to the Dashboard, which acts as the central coordination point of the framework. Authentication is handled through an external identity provider, ensuring secure user access. The Dashboard interfaces with an LLM backend to support root cause analysis and message interpretation, while exposing higher-level features such as environment visualisation and intent-based interaction. These components collectively enable real-time observability, LLM- and RAG-assisted analysis, intent-driven operational control, and graph-based exploration of cloud-native environments across multiple abstraction layers.

\section{Implementation Details}

The RCA framework comprises two main modules: the Core and the Dashboard. The Core encapsulates the analytical engines and orchestration logic, while the Dashboard provides the user-facing interaction layer. 

The Core manages log ingestion, error detection, and coordination with the LLM-based analysis pipeline. User inputs are preprocessed for intent detection and entity extraction, while collected logs are normalised and correlated across components using dependency graphs to identify and rank likely root causes. The Core integrates different LLM models to enrich analytical results with contextual reasoning and actionable insights, supports synchronous and asynchronous responses, persists operational metadata in PostgreSQL, and executes Kubernetes actions inferred from user intents. 

The Dashboard serves as the observability interface, enabling users to submit queries, visualise real-time logs, monitor Kubernetes resources, and review analysis outcomes. It communicates with the Core through secure APIs and presents structured results via textual summaries and graphical views. The Dashboard also visualizes environment topology and highlights detected anomalies, supporting conversational interaction and extensibility through modular User Interface (UI) components.

\section{Live Demonstration Workflow}

The live demonstration presents the framework across both the analysis layer, commonly addressed in existing SoA, and the interaction layer, enabling real-time human-in-the-loop diagnosis and operational control. The framework is deployed in a Kubernetes environment together with two target applications for log and error analysis: OWASP Juice Shop and PostgreSQL. OWASP Juice Shop is a deliberately vulnerable Node.js-based e-commerce application exposing OWASP Top Ten security flaws, commonly used for security experimentation and benchmarking. PostgreSQL provides persistent storage for application data, forming the database layer of the containerised experimental setup.

\begin{figure}[!htbp]
\centerline{\includegraphics[width=0.85\linewidth]{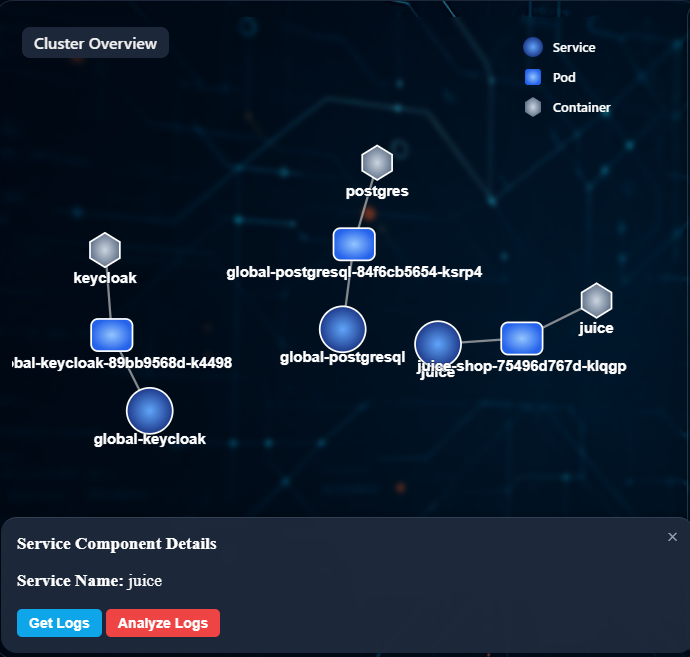}}
\caption{Interactive topology view and root cause analysis}
\label{fig:intent_and_interaction}
\end{figure}

Authentication is performed through a login interface. After successful authentication, users provide the kubeconfig and namespace via the conversational interface, enabling secure access to the target Kubernetes environment and granting access for the RCA engine to start the observability ingestion process. Subsequently, real-time application logs and error events are visualised, while the intent-driven chat supports interactive diagnosis. 

The demonstration includes a cascading failure triggered by an application attempting to access a database table that is missing or unavailable. The cause of this error is automatically identified, and all subsequent errors are explained through conversational RCA. The system also exposes an interactive topology view spanning deployments, services, and pods (Figure \ref{fig:intent_and_interaction}), allowing users to link detected anomalies with structural relationships across the environment or increase their topology knowledge.

\begin{figure}[!htbp]
\centerline{\includegraphics[width=0.85\linewidth]{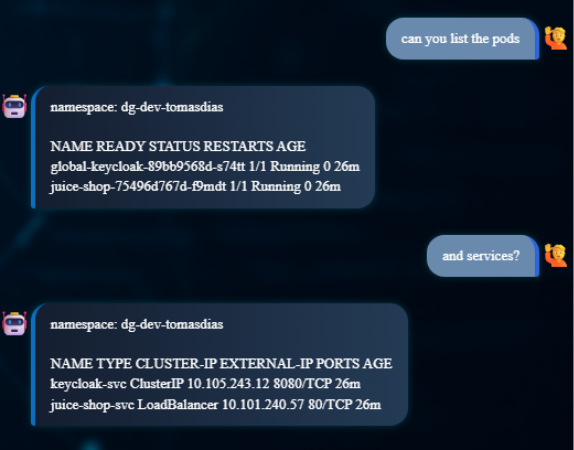}}
\caption{Analyse system with natural language}
\label{fig:nlp}
\end{figure}

Figure \ref{fig:nlp} presents the conversational interface, which enables pod-level RCA and operational queries using natural language, abstracting Kubernetes complexity and eliminating the need for command-line interaction.

\section{Preliminary Evaluation}

Preliminary evaluations indicate that the LLM can perform RCA up to second-order application dependencies, while also identifying correlations between error events within individual pods. Moreover, the model effectively interprets user intent and autonomously executes Kubernetes commands, eliminating the need for direct interaction with the cluster. These findings demonstrate the feasibility of leveraging LLM-assisted reasoning to tightly couple observability data with operational actions, enabling human-in-the-loop diagnosis and significantly accelerating remediation workflows in cloud-native environments.

Furthermore, integrating multimodal observability signals with intent-driven conversational interaction substantially reduces operator cognitive load by abstracting low-level Kubernetes complexity. Through the combined use of dependency graph modelling, real-time log analysis, and LLM-assisted contextual reasoning, the framework enables interactive exploration across both application and infrastructure layers.

\section{Conclusion \& Future Work}

This demo presents an end-to-end RCA framework for cloud-native environments that combines multimodal observability analysis with an intent-driven conversational interface. By integrating real-time log ingestion, dependency graph modelling, and LLM-assisted reasoning within a unified dashboard, the system enables interactive RCA and operational control without requiring Kubernetes expertise. The demonstration illustrated practical workflows on a Kubernetes testbed using OWASP Juice Shop and PostgreSQL, highlighting the framework’s ability to support human-in-the-loop diagnosis across application and infrastructure layers.

Future work will focus on extending multimodal ingestion to include distributed traces and performance metrics, enhancing causal inference capabilities, and improving scalability for large-scale microservice deployments.

\section*{Acknowledgment}
This work was supported in part by the EU's HE Research and Innovation programme HORIZON-CL3-2023-CS-01-01 under the MIRANDA project (Grant No. 101168144) and by the EU's Digital Europe Programme DIGITAL-ECCC-2024-DEPLOY-CYBER-07-KEYTECH under the project ENFORCE (Grant No. 101249431). The views expressed in this contribution are those of the authors and do not necessarily represent the project nor the Commission.

\par\medskip
\noindent\textbf{Published version.}
P. R. Tom\'as, T. Dias, M. Neto, L. Rosa, J. Proen\c{c}a,
T. Cruz, and L. Cordeiro, ``Demo: Intent-Driven Conversational
Root Cause Analysis in Kubernetes Using LLMs and Dependency Graphs,''
in \emph{2026 IEEE/IFIP Network Operations and Management Symposium (NOMS)},
2026, pp.~1--3.
\href{https://doi.org/10.1109/NOMS69089.2026.11668309}%
     {DOI: 10.1109/NOMS69089.2026.11668309}.
\par

\vspace{12pt}


\begin{thebibliography}{00}
\bibitem{b1}
J. Soldani and A. Brogi, ``Anomaly detection and failure root cause analysis in (micro)service-based cloud applications: A survey,'' \textit{ACM Computing Surveys}, vol. 55, no. 3, pp. 1--39, 2022.
\bibitem{b2}
R. Rouf, M. Rasolroveicy, M. Litoiu, S. Nagar, P. Mohapatra, P. Gupta, and I. Watts, ``InstantOps: A joint approach to system failure prediction and root cause identification in micro-services cloud-native applications,'' in \textit{Proc. 15th ACM/SPEC Int. Conf. on Performance Engineering}, May 2024, pp. 119--129.
\bibitem{b3}
Y. Gan \textit{et al.}, ``Sleuth: A trace-based root cause analysis system for large-scale micro-services with graph neural networks,'' in \textit{Proc. 28th ACM Int. Conf. on Architectural Support for Programming Languages and Operating Systems (ASPLOS)}, vol. 4, 2023.
\bibitem{b4}
R. Ding \textit{et al.}, ``TraceDiag: Adaptive, interpretable, and efficient root cause analysis on large-scale microservice systems,'' in \textit{Proc. 31st ACM Joint Eur. Software Engineering Conf. and Symp. on the Foundations of Software Engineering (ESEC/FSE)}, 2023, pp. 1762--1773.
\bibitem{b5}
Y. Gan, M. Liang, S. Dev, D. Lo, and C. Delimitrou, ``Sage: Practical and scalable ML-driven performance debugging in micro-services,'' in \textit{Proc. 26th ACM Int. Conf. on Architectural Support for Programming Languages and Operating Systems (ASPLOS)}, 2021, pp. 135--151.
\bibitem{b6}
Y. Sun \textit{et al.}, ``Interpretable failure localization for microservice systems based on graph autoencoder,'' \textit{ACM Transactions on Software Engineering and Methodology}, vol. 34, no. 2, pp. 1--28, 2025.
\bibitem{b7}
Y. Han \textit{et al.}, ``The potential of one-shot failure root cause analysis: Collaboration of the large language model and small classifier,'' in \textit{Proc. 39th IEEE/ACM Int. Conf. on Automated Software Engineering (ASE)}, 2024.
\bibitem{b9}
Y. Chen, H. Xie, M. Ma, Y. Kang, X. Gao, L. Shi, Y. Cao, X. Gao, H. Fan, M. Wen, \textit{et al.}, ``Automatic root cause analysis via large language models for cloud incidents,'' in \textit{Proc. 19th Eur. Conf. on Computer Systems (EuroSys)}, 2024, pp. 674--688.
\bibitem{b11}
Z. Wang, Z. Liu, Y. Zhang, A. Zhong, J. Wang, F. Yin, L. Fan, L. Wu, and Q. Wen, ``RcAgent: Cloud root cause analysis by autonomous agents with tool-augmented large language models,'' in \textit{Proc. 33rd ACM Int. Conf. on Information and Knowledge Management (CIKM)}, 2024, pp. 4966--4974.


\end{thebibliography}
\end{document}